\documentclass[runningheads]{llncs}
\usepackage[T1]{fontenc}
\usepackage{newtxtext}  
\usepackage[varvw]{newtxmath}       % selects Times Roman as basic font
\usepackage{graphicx}
\usepackage{booktabs}
\usepackage{adjustbox}
\usepackage{multirow}
\usepackage{hyperref}
\usepackage{color}
\usepackage{xcolor}
\usepackage{array}
\usepackage{makecell}
\usepackage{tabularx}

\usepackage[acronym,nonumberlist]{glossaries}
\glsdisablehyper
\newacronym{eo}{EO}{electro-optical}
\newacronym{fm}{FM}{foundation model}
\newacronym{genai}{GenAI}{generative artificial intelligence}
\newacronym{gis}{GIS}{geographic information system}
\newacronym{gpu}{GPU}{graphics processing unit}
\newacronym{ml}{ML}{machine learning}
\newacronym{mtp}{MTP}{multi-task pretraining}
\newacronym{nlp}{NLP}{natural language processing}
\newacronym{rs}{RS}{remote sensing}
\newacronym{vit}{ViT}{vision transformer}
\begin{document}
\title{Automated Evaluation Framework for Training Remote Sensing Foundation Models}
\titlerunning{Automated Evaluation for Remote Sensing Foundation Models} % Add this line
%
% If the paper title is too long for the running head, you can set
% an abbreviated paper title here
%s
\author{
Shivangi Sarkar\textsuperscript{*}\inst{1}\orcidID{0009-0003-7281-7511} \and
Heidys Cabrera\textsuperscript{*}\inst{1}\orcidID{0009-0000-9811-8856} \and
Charith Wickrema\inst{1}\orcidID{0009-0006-2679-4453} \and
Eliza Mace\inst{1}\orcidID{0009-0000-0305-7449} \and
Nicole K. Lape\inst{1}\orcidID{0000-0003-0361-8060}\and
Sravya Kotamraju\inst{1}\orcidID{0009-0002-6087-6381}\and
Eric Hughes\inst{1}\orcidID{0009-0002-1509-353X} \and
Guido Zarrella\inst{1}\orcidID{0000-0002-5770-0257} }
\authorrunning{Sarkar and Cabrera}
% First names are abbreviated in the running head.
% If there are more than two authors, 'et al.' is used.
%
\institute{The MITRE Corporation, McLean VA 22102, USA\\
\email{\{ssarkar,hcabrera,cwickrema,emace,\\
nflett,skotamraju,hughes,jzarrella\}@mitre.org}\\
\url{https://www.mitre.org/}}
\maketitle              % typeset the header of the contribution
\begingroup
\renewcommand{\thefootnote}{*}
\footnotetext{Equal contributors.}
\endgroup

\begin{abstract}
    Large-scale remote sensing (RS) foundation model training can consume substantial computational resources before model failures or limits on downstream utility become apparent. We present an in-training evaluation framework that provides periodic checkpoint-level visibility into model behavior throughout training. The framework evaluates intermediate checkpoints, monitors optimization and validation trends across independently seeded runs, and assists with the identification of unstable training behavior. The evaluation pipeline measures representation quality on remote sensing downstream tasks before completion of a full training run. The pipeline features object detection, semantic segmentation, image classification, and reconstruction, including datasets from GEO-Bench, as well as DIOR-R and fMoW. We apply the framework to Vision Transformer models ranging from ViT-B through ViT-G, and to training configurations informed by compute-scaling principles. By coupling training diagnostics with recurring downstream evaluation, the framework helps distinguish promising training configurations from runs that warrant early investigation. This capability supports more informed and efficient comparison of model architectures, token budgets, and dataset choices under data and compute constraints. The proposed approach provides a reusable evaluation capability for improving the reliability, observability, and resource efficiency of remote sensing foundation model development.
\end{abstract}
\glsresetall
\section{Introduction}

Foundation model training involves numerous design choices, including backbone size, training token budget, dataset composition, sampling strategy, and optimization settings, each of which may require systematic ablation. However, completing a full training run for every candidate configuration can be prohibitively expensive. Researchers therefore need evidence not only that optimization is progressing, but also that the learned representations are becoming increasingly useful for the intended downstream tasks. Evaluating downstream performance throughout training provides this evidence and can help identify configurations that warrant further investigation or continued training before committing additional computational resources.

\subsection{Guiding Questions}
The goal of this study is to assess how per-checkpoint evaluation can provide evidence of downstream utility during training, support the monitoring of large-scale training runs, and inform decisions across experimental configurations. We investigate three guiding questions: 
\begin{itemize}
  \item[\textbullet] How does downstream performance evolve as training progresses?
  \item[\textbullet] Can automatically collected task metrics, reconstruction outputs, and parameter diagnostics identify conditions that warrant human investigation?
  \item[\textbullet] Can a consistent evaluation workflow support targeted comparisons of data representation and optimizer configurations across checkpoints?
\end{itemize}
Our case studies address these questions through illustrative diagnostic examples.

\subsection{Motivation}
The operational challenge is to make downstream evidence available consistently and early enough to inform training decisions. When
evaluation is configured manually, researchers must repeatedly prepare checkpoints, select tasks, submit jobs, monitor execution,
and associate outputs with the corresponding training experiment. This burden grows with the number of runs, saved checkpoints, and
evaluation targets. Deferring evaluation until training is complete also removes the opportunity to use intermediate results to revise ongoing experiments. Moreover, differences in task selection or incomplete records of evaluation settings can make comparisons
across experimental variants difficult to interpret. A useful evaluation workflow must therefore address both the timeliness of feedback and the traceability of the evidence being compared.

We present an automated, checkpoint-driven evaluation framework that integrates recurring downstream assessment into large-scale RS foundation model development. Saved checkpoints and their associated metadata enter a configured evaluation workflow, which submits asynchronous jobs through Slurm\footnote{https://slurm.schedmd.com/documentation.html}.
Slurm is deployed and managed on-premises, while training continues. For each checkpoint, MLflow\footnote{https://mlflow.org/docs/latest} records the associated experiment parameters, evaluation results, and run statuses, providing a traceable record of evaluation progress. Applying a consistent evaluation protocol within each ablation study supports repeatable comparisons across checkpoints and experimental configurations.

The evaluation suite combines image classification, semantic segmentation, and object detection, along with reconstruction diagnostics. We apply the framework to Vision Transformer (ViT) backbones ranging from ViT-B (86M parameters) through ViT-G (1.8B parameters) and to training experiments informed by compute-scaling considerations. Empirical vignettes illustrate how automated evaluation helped identify training issues early, guiding investigations and corrective actions that informed subsequent experimental decisions.

\subsection{Contributions}
The contributions of this work are:
\begin{itemize}
    \item[\textbullet] An architecture checkpoint-level evaluation 
    integrating asynchronous Slurm execution with MLflow-backed
    experiment tracking.

    \item[\textbullet] A configurable evaluation suite spanning classification,
    semantic segmentation, object detection, and reconstruction
    for the reported RS foundation model experiments.

    \item[\textbullet] Empirical case studies illustrating how recurring
    checkpoint evaluation and complementary diagnostics support
    failure investigation and compute-aware selection among
    model, data, and training configuration ablations.
\end{itemize}

\section{Related Work}

\subsection{Remote Sensing Foundation Models}

Remote sensing (RS) foundation models build on advances in visual representation learning and pretraining strategies adapted to geospatial imagery. DINO demonstrated that self-distillation without labels can produce transferable Vision Transformer representations~\cite{dino}, while the masked autoencoder (MAE) established masked image reconstruction as a scalable self-supervised learning objective~\cite{mae}. Within remote sensing, Scale-MAE introduced ground-scale-aware positional encoding and multiscale reconstruction to account for differences in spatial resolution~\cite{scalemae}. Multi-Task Pretraining (MTP) jointly optimizes semantic segmentation, instance segmentation, and rotated object detection to improve transfer across remote sensing tasks~\cite{mtp}. Collectively, these approaches illustrate the range of pretraining objectives and architectural choices used to learn representations suited to the spectral, spatial, and task-specific properties of remote sensing imagery.

Prior work on DINOv3 examined how representation quality evolves during large-scale self-supervised pretraining on natural and satellite imagery. The authors reported that image classification performance can improve while dense-prediction performance deteriorates during extended training, motivating the development of their Gram-anchoring method~\cite{dinov3}. This finding illustrates why improvement on one task should not be treated as evidence of uniformly improving representations. In our previous work, we investigated data and model scaling using the Akupara dataset, documented optimization behavior under large-scale training, and identified the relationship between optimization task loss and downstream remote sensing performance as a direction for further investigation~\cite{wickrema2025scaling}. Together, these observations motivate examining downstream behavior alongside training diagnostics when assessing the progress of large-scale pretraining.

\subsection{Remote Sensing Evaluation Benchmarks}

Evaluation benchmarks provide complementary measures of representation quality and task transfer. GEO-Bench was introduced as a standardized benchmark suite for assessing foundation models across diverse Earth observation datasets and tasks, and its classification and semantic segmentation datasets enable assessment of transfer behavior across these tasks~\cite{lacoste2023geobench}. For object detection, DIOR-R provides large-scale optical remote sensing imagery with object-level annotations~\cite{diorr}, while fMoW provides globally diverse satellite imagery, temporal observations, metadata, and bounding box
annotations~\cite{fmow}.Table~\ref{tab:evaluation_datasets} summarizes the benchmark datasets and their corresponding prediction tasks.

\begin{table}[htbp]
    \centering
    \caption{Overview of remote sensing benchmark datasets,
    evaluation tasks, and number of classes.}
    \label{tab:evaluation_datasets}
    \small
    \begin{tabular}{llcl}
        \toprule
        \textbf{Task} &
        \textbf{Dataset} &
        \textbf{Classes} &
        \textbf{Description} \\
        \hline

        \multirow{6}{*}{\shortstack{Classification\\(GEO-Bench)}}
        & m-eurosat & 10 & Land-cover classification \\
        & m-bigearthnet & 43 & Multi-label land-cover classification \\
        & m-so2sat & 17 & Local climate zone classification \\
        & m-forestnet & 12 & Forest-change classification \\
        & m-brick-kiln & 2 & Brick kiln presence \\
        & m-pv4ger & 2 & Solar panel presence \\

        \hline

        \multirow{6}{*}{\shortstack{Semantic\\Segmentation\\(GEO-Bench)}}
        & m-chesapeake-landcover & 7 & Land-cover segmentation \\
        & m-cashew-plantation & 7 & Cashew plantation segmentation \\
        & m-SA-crop-type & 10 & Crop-type segmentation \\
        & m-NeonTree & 2 & Tree canopy segmentation \\
        & m-nz-cattle & 2 & Cattle segmentation \\
        & m-pv4ger-seg & 2 & Solar panel segmentation \\

        \hline

        \multirow{2}{*}{Detection}
        & DIOR-R & 20 & Remote sensing oriented object detection \\
        & fMoW & 62 & Geospatial object detection \\
        
        \hline
         \multirow{1}{*}{Reconstruction}
        & \shortstack[l]{Pretraining data \\ GEO-Bench}
        & --
        & \shortstack[l]{Qualitative assessment of\\image reconstruction} \\
        \bottomrule
    \end{tabular}
\end{table}

These benchmarks support distinct forms of assessment. KNN and linear-probe classification measure the quality of frozen representations with relatively lightweight evaluation procedures, whereas semantic segmentation and object detection assess transfer through task-specific downstream models. Reconstruction provides complementary qualitative evidence of image structure and feature recovery, rather than replacing task-specific evaluation.

\subsection{Experiment Tracking and MLOps}

Experiment-tracking platforms such as MLflow support the recording of parameters, metrics, artifacts, and relationships among runs throughout the machine learning lifecycle~\cite{zaharia2018mlflow}. Cluster schedulers such as Slurm provide the resource-management mechanisms needed to execute training and evaluation workloads at scale~\cite{yoo2003slurm}. Together, these systems support traceable organization of checkpoints, task executions, and result artifacts in long-running remote sensing pretraining experiments.

\subsection{Scaling and Ablations} 

Scaling studies characterize how training behavior changes with dataset size, model capacity, and training configuration, informing the design of large-scale foundation model experiments. In our previous work, we investigated these relationships to develop practical training strategies for high-resolution
RS imagery~\cite{wickrema2025scaling}. Our concurrent work \emph{Pale Blue Dot on a Dime: Compute-Efficient Foundation Model Pretraining for Remote Sensing} extends these scaling analyses~\cite{wickrema2026palebluedot}. Ultimately, these pretraining scaling approaches must be assessed using downstream task evaluations to confirm whether reducing loss reliably translates into better downstream task performance. 

Before launching full-scale experiments, ablation studies are essential for isolating individual training variables and establishing clear cause-and-effect relationships for each training component. By holding architecture and training dynamics constant while adjusting a single factor, controlled ablations help compare settings while limiting confounding~\cite{wickrema2025scaling}. Early ablations provide the understanding needed to avoid costly trial-and-error and allow researchers to direct constrained resources toward stable configurations.

\section{Framework Design and Implementation}

\subsection{Design Goals}

Manual downstream evaluation requires researchers to repeatedly configure, submit, and monitor evaluation jobs, delaying insight into model performance. This burden becomes more pronounced when comparing many experimental configurations. The evaluation framework was therefore designed to provide timely checkpoint-level feedback, repeatable task selection, and traceable evaluation artifacts and job status while supporting asynchronous Slurm execution. 

The framework consists of four connected components: an evaluation inbox, a watcher script, an evaluation runner, and MLflow-backed traceability and result tracking. Together, these components automatically route saved checkpoints into a configured downstream evaluation pipeline and link the resulting outputs and status information to the originating training run. This provides a consistent view of downstream model behavior as training progresses.

The framework automates checkpoint discovery, evaluation job submission, scheduler status refresh, and the association of evaluation artifacts and metrics with their originating training runs. It does not automatically diagnose the causes of anomalous results or select a universally optimal training configuration. Instead, the resulting checkpoint-level evidence is intended to support human investigation and experimental decision-making.

This separation between training and automated evaluation also provides a foundation for future integration with autonomous experimentation workflows, such as Karpathy's AutoResearch~\cite{karpathy_autoresearch}. In such workflows, checkpoint-level downstream metrics could serve as additional feedback for evaluating experimental configurations and guiding subsequent training decisions. 

Training runs were implemented with the Geospatial Pretraining Toolkit (GPTK)\footnote{https://github.com/bair-climate-initiative/scale-mae} using Hydra-composed\footnote{https://github.com/hydra-ecosystem/hydra} experiment configurations and PyTorch Lightning\footnote{https://github.com/lightning-ai/pytorch-lightning} training callbacks.

\subsection{Evaluation Pipeline}

\begin{figure}[htbp]
    \centering
    \includegraphics[width=\linewidth]{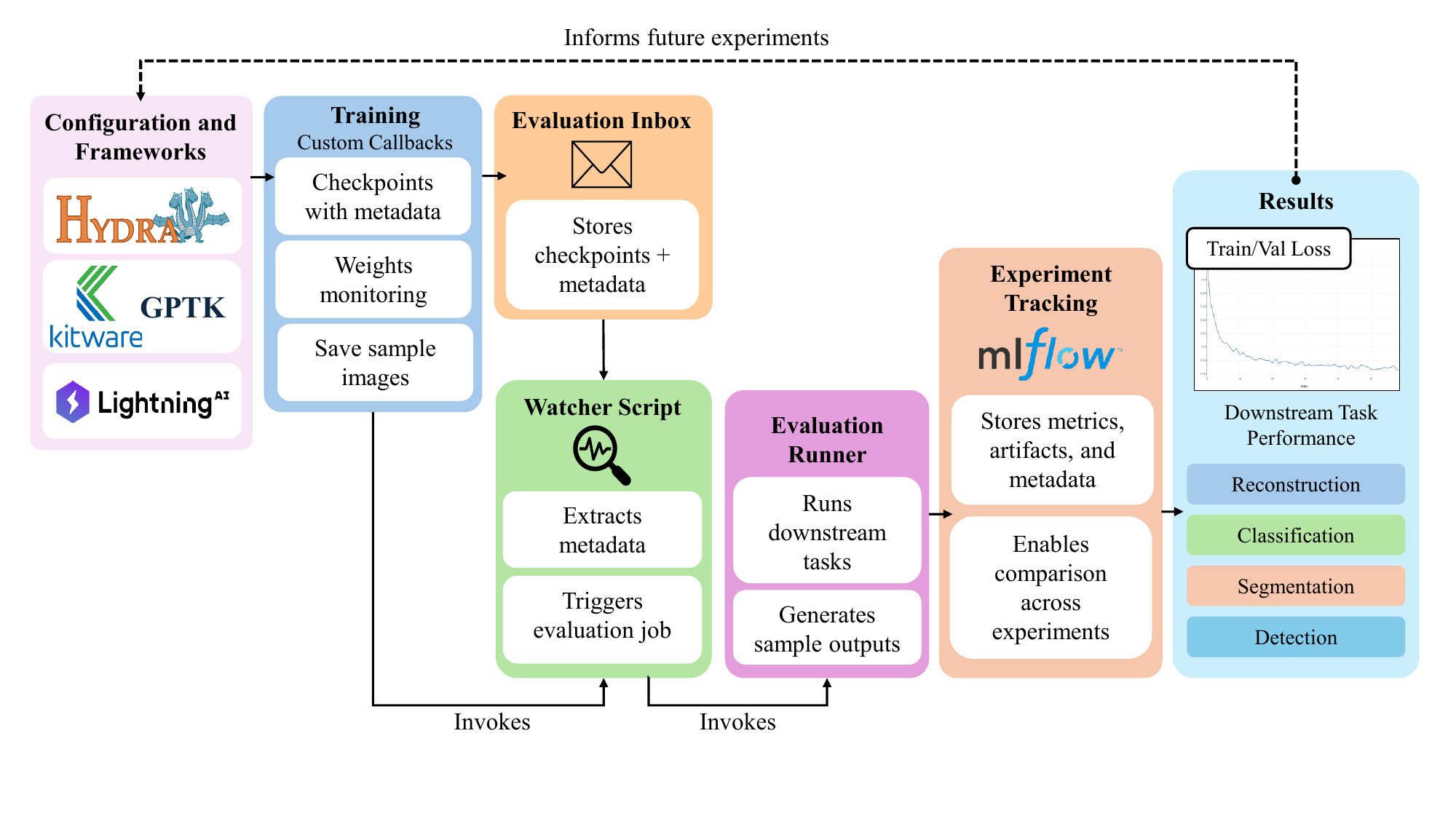}
    \Description{Workflow diagram showing saved model
    checkpoints entering an automated evaluation pipeline,
    with watcher-based discovery, Slurm task execution,
    and MLflow experiment tracking.}
    \caption{Automated evaluation pipeline. Saved checkpoints are discovered by a watcher script, evaluated through Slurm downstream tasks, and linked to MLflow for checkpoint-level tracking of metrics, artifacts, and job status.}
    \label{fig:eval-pipeline}
\end{figure}

Figure~\ref{fig:eval-pipeline} summarizes the checkpoint-driven workflow from training-side checkpoint creation through downstream job execution and MLflow tracking. Training callbacks place each saved checkpoint file and its matching metadata JSON sidecar in the evaluation inbox. The metadata identifies the originating MLflow training run, checkpoint epoch, training configuration, artifact locations, and requested evaluation targets. A persistent watcher script scans the inbox for new checkpoint-metadata pairs and invokes the evaluation runner when an eligible pair is found.

For each checkpoint, the runner can restrict execution to selected datasets or downstream tasks, allowing a common training workflow to support different evaluation needs without modifying the training run. It then creates or reuses an MLflow child run within the parent training run's experiment, submits the selected downstream jobs to Slurm, and records job identifiers, output locations, artifacts, and metrics. Each evaluation target is tracked as \texttt{REQUESTED}, \texttt{SUBMITTED}, \texttt{RUNNING}, \texttt{DONE}, \texttt{FAILED}, or \texttt{SKIPPED}. When the requested evaluations have completed, the framework summarizes available metrics on the parent training run at the corresponding checkpoint epoch. This structure preserves detailed checkpoint-level records while allowing downstream trajectories to be compared directly with training metrics. Appendix~\ref{app:pipeline-operations} describes checkpoint handoff, state recovery, failure handling, and operating modes in detail.

\subsection{Evaluation Suite}

Our framework supports three downstream task families—classification, semantic segmentation, and object detection—alongside reconstruction diagnostics. The classification step includes linear-probe and KNN classification and is benchmarked on m-eurosat, m-forestnet, m-brick-kiln, m-so2sat, m-bigearthnet, and m-pv4ger from GEO-Bench. Additionally, semantic segmentation targets m-SA-crop-type, m-pv4ger-seg, m-nz-cattle, m-NeonTree, m-cashew-plantation, and m-chesapeake-landcover from GEO-Bench~\cite{lacoste2023geobench}. The object detection downstream task is performed on the DIOR-R~\cite{diorr} and fMoW~\cite{fmow} datasets. For fMoW detection evaluation, the test partition was excluded from pretraining data mixtures and downstream detector fitting; Faster R-CNN \cite{ren2015fasterrcnn} components were trained using the fMoW training and validation partitions and evaluated through inference on the test partition. Detailed partition use and benchmark interpretation are provided in Appendix~\ref{app:fmow-partition-use}. Finally, to qualitatively assess reconstruction behavior we also observe performance on reconstruction of training samples along with a select subset of GEO-Bench imagery. Reconstruction monitoring uses the masked autoencoder decoder already present in the ViTScaleMAE pretraining model; no separately trained reconstruction decoder is introduced for evaluation. The broader checkpoint-discovery, submission, tracking, and result-linkage workflow is model-agnostic, but this particular reconstruction diagnostic requires a model that can generate image reconstructions. Models without a reconstruction head can still use the downstream classification, segmentation, and detection components of the framework.

\section{Experimental Setup}

\subsection{Computing Environment}

Experiments were executed on MITRE's Federal AI Sandbox~\cite{mitre_federal_ai_sandbox_2026}, a Slurm-managed high-performance computing cluster using NVIDIA H100 GPUs each with 80 GB of memory. Training and downstream evaluations were submitted as independent Slurm jobs, allowing evaluation to proceed asynchronously without blocking the training process. The platform provides separate major and minor Slurm partitions.
The major partition provides dedicated resource allocations to individual teams on a rotating basis to support large-scale workloads, whereas the minor partition consists of a shared resource pool available to users on a first-come, first-served basis. In this study, large-scale training runs were submitted to the major partition and downstream evaluation jobs to the minor partition. 

Resource allocations were configured by workload: large-scale training jobs were launched on up to 15 nodes with 8 GPUs each, for a maximum of 120 GPUs. Downstream evaluations used task-specific allocations based on their computational requirements. This separation enabled the framework to monitor and evaluate saved checkpoints while training jobs continued to produce new checkpoints.

\subsection{Training and Evaluation Protocol}

We pretrained masked autoencoders using GPTK’s ViTScaleMAE implementation with base (86M parameters), large (303M parameters), and giant (1.8B parameters) encoder backbones. The long-horizon data mixture experiments used three-channel image chips with an input size of 448 pixels, a ViT patch size of 4 pixels, and a masking ratio of 0.75. Experiment-specific training configurations are described in the corresponding vignettes.
% The evaluated backbone configurations included ViTScaleMAE-base, -large, and -giant models, with 12, 24, and 48 encoder layers and hidden dimensions of 768, 1024, and 1664, respectively. Training used mixed-precision distributed data parallelism and gradient clipping with a maximum norm of 1.

% For the primary data mixture experiments, we used AdamW with a learning rate of $10^{-4}$ and weight decay of $10^{-4}$. The learning rate schedule used a 1,000-step period with 10\% warmup and 10\% cooldown. Jobs used eight GPUs on one Slurm node, a per-process batch size of 40, and gradient accumulation over 15 steps. These experiments ran for 5,000 training steps, validated every 500 steps, and saved checkpoints every 500 or 1,000 steps, depending on the launch configuration. Optimizer and training duration settings differed for the diagnostic vignettes; those differences are noted with the corresponding results.

Table~\ref{tab:eval-protocol} summarizes the evaluation protocols. KNN classification was used as a rapid measurement of frozen representation quality, while semantic segmentation and object detection provided task-specific transfer measurements. Reconstruction was used as a qualitative diagnostic of the pretrained model and its input processing pipeline. 
% Unless otherwise stated, comparisons within a vignette modify only the factor identified in that vignette; configurations that differ in additional ways are presented as diagnostic case studies rather than controlled ablations.

\begin{table}[t]
\caption{Configured downstream evaluation protocols.}
\label{tab:eval-protocol}
\centering
\small
\renewcommand{\arraystretch}{1.12}
\setlength{\tabcolsep}{3pt}

\begin{tabular}{
>{\raggedright\arraybackslash}p{0.19\columnwidth}
>{\raggedright\arraybackslash}p{0.26\columnwidth}
>{\raggedright\arraybackslash}p{0.34\columnwidth}
>{\raggedright\arraybackslash}p{0.14\columnwidth}}
\toprule
\textbf{Task} &
\textbf{Datasets} &
\textbf{Configured procedure} &
\textbf{Reported metric} \\
\hline

KNN classification &
m-eurosat, m-forestnet, m-brick-kiln, m-pv4ger &
Frozen-feature KNN evaluation at
$k \in \{10,20,100,200\}$. &
Top-1 Accuracy \\
\hline

Linear classification &
%KNN classification datasets, m-bigearthnet &
m-eurosat, m-forestnet, m-brick-kiln, m-pv4ger,  m-bigearthnet 
& Train a linear classifier on frozen checkpoint features. &
Accuracy  \\
\hline

Semantic segmentation &
m-SA-crop-type, m-pv4ger-seg, m-nz-cattle, m-NeonTree,
m-cashew-plantation, m-chesapeake-landcover &
Dense Prediction Transformer (DPT)-based semantic segmentation with
dataset-specific output classes. &
Mean Intersection over Union (mIoU) \\
\hline

Object detection &
DIOR-R, fMoW &
Benchmark-specific detection finetuning
and test set evaluation using Faster R-CNN. &
Mean Average Precision (mAP) \\
\hline

Reconstruction &
Pretraining data, GEO-Bench samples &
Generate checkpoint reconstructions for qualitative
monitoring of imagery and input processing behavior. &
L1, L2 losses \\

\bottomrule
\end{tabular}
\end{table}

\subsection{Training-Side Callbacks}
\label{sec:training-callbacks}

The framework extends the training process with PyTorch Lightning callbacks that produce checkpoint, parameter, and imagery artifacts without requiring manual intervention during a run. These callbacks connect the training process to the evaluation pipeline and MLflow tracking infrastructure, making intermediate model state and diagnostic evidence available as training progresses.

\paragraph{Checkpoint mirroring and metadata.}
After a checkpoint is saved, the checkpoint and metadata callback uploads it to the originating MLflow run, creates a matching metadata JSON sidecar, and copies both files to the evaluation inbox. The metadata records the MLflow run and experiment identifiers, checkpoint epoch and score, training configuration location,
model network configuration, and local and MLflow artifact paths. The checkpoint is copied before its metadata sidecar, allowing the sidecar to serve as the readiness signal used by the watcher. This callback provides the training-side handoff that enables newly saved checkpoints to enter the automated evaluation workflow.

\paragraph{Parameter magnitude monitoring.}
\label{sec:parameter-maginute-monitoring-callback}
The weight-monitoring callback records parameter statistics for selected trainable modules throughout training. The configured monitoring set includes early, middle, and late encoder dense layers, together with the patch embedding projection and encoder layer normalization module. For each monitored module,
the callback computes mean and maximum absolute parameter magnitude and logs these values to MLflow at configured training intervals. At the end of training, it also saves sampled parameter values and their associated training steps in a compressed artifact. These measurements support comparison of parameter trajectories across runs and enabled the parameter-shrinkage diagnosis described in Section~\ref{sec:parameter-shrinkage}.

\paragraph{Training chip preservation for reconstruction.}
The training image callback preserves representative input chips from the final training batch of each epoch. It saves a configurable number of chips as TIFF files, generates optional PNG previews, and writes a KWCoco manifest JSON containing chip paths and available sample metadata, such as image identity, source path, channels, and ground-sample distance when available. These artifacts are also logged to MLflow. The reconstruction evaluation uses the saved KWCoco manifest to reconstruct recently observed training chips from a selected checkpoint. Thus, the callback provides input imagery for reconstruction monitoring while retaining its association with the originating training run.

\section{Systems Evaluation and Case Studies}

The following vignettes illustrate how automated checkpoint-level evaluation supports model development beyond performance measurement, providing continuous feedback to identify unexpected behavior, investigate its causes, and assess corrective changes throughout training.

\subsection{Vignette 1: Selecting the Training Data Mix}

We investigated data mixtures that supplemented the Akupara dataset with publicly available remote sensing imagery from fMoW~\cite{fmow}, RarePlanes~\cite{shermeyer2021rareplanes}, and xView~\cite{lam2018xview}. These experiments analyzed whether increasing the diversity of training imagery could improve the learned representations. Details of the broader data mixture study are provided in~\cite{wickrema2026palebluedot}. 

The fMoW dataset is distributed in two representations: fMoW-full, containing four- and eight-band multispectral TIFF imagery, and fMoW-RGB, containing imagery converted to three-channel RGB JPEGs. In our experiments, we selected only the red, green, and blue channels from both datasets, resized the images to $448 \times 448$ pixels, and applied min--max normalization.

\begin{figure}[!t]
    \centering
    \includegraphics[width=\linewidth]{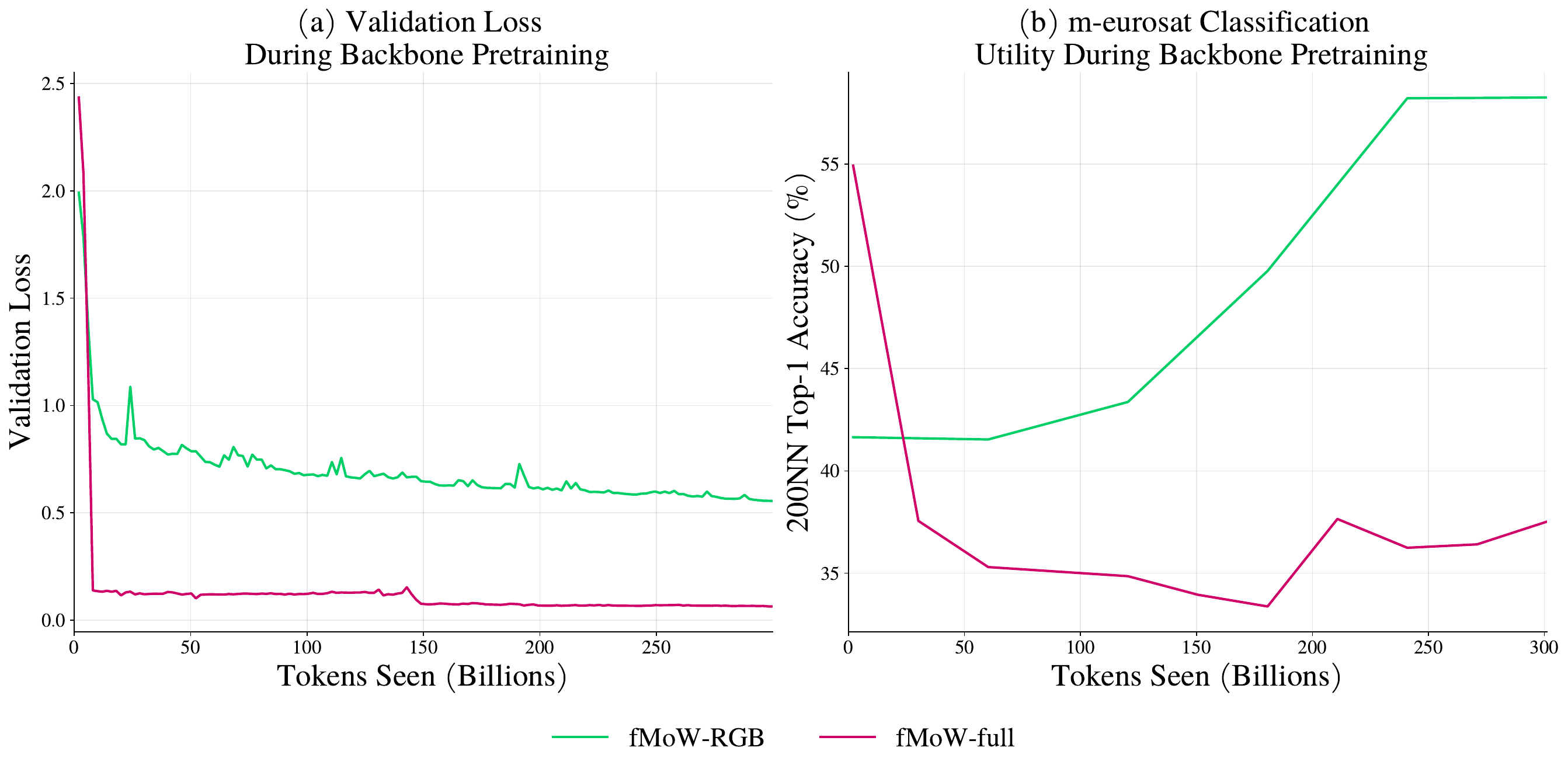}
    \caption{(a) Validation loss and (b) downstream KNN top-1 classification accuracy over saved checkpoints for ViTScaleMAE-base models pretrained using fMoW-full or fMoW-RGB. Although fMoW-full attained lower validation loss, its final downstream KNN accuracy was approximately 20\% lower than fMoW-RGB.}
    \Description{Two plots comparing validation loss and nearest-neighbor classification accuracy across checkpoints for fMoW-full and fMoW-RGB models. Lower validation loss does not correspond to higher classification accuracy.}
    \label{fig:fmow-loss-knn}
\end{figure}

Across the configurations examined, fMoW-full models achieved lower loss earlier in training than fMoW-RGB models, yet showed poorer downstream performance. Checkpoint-level evaluation revealed this divergence Figure~\ref{fig:fmow-loss-knn}, highlighting the limitations of using loss alone to assess representation quality.

% Across the configurations examined, models trained with fMoW-full achieved lower loss earlier in training than those trained with fMoW-RGB. Based on loss alone, this behavior could suggest more favorable training progress for the fMoW-full configuration. However, checkpoint-level downstream evaluation revealed the opposite trend: despite its lower loss, the fMoW-full configuration  exhibited lower downstream performance than the corresponding fMoW-RGB configuration. Figure~\ref{fig:fmow-loss-knn} illustrates this divergence between the loss trajectories and downstream evaluation performance across checkpoints.

To further assess the transferability of the learned representations, we evaluated the fMoW-full and fMoW-RGB configurations on object detection and semantic segmentation tasks using the final checkpoints, each trained on approximately 300 billion tokens. All pretrained backbone parameters were kept frozen during downstream evaluation. Table~\ref{tab:fmow-downstream} summarizes the results, while Appendices~\ref{app:downstream-eval-config} and~\ref{app:fmow-pretraining-config} provide the downstream evaluation protocols and pretraining configurations, respectively.

% \begin{table}[htbp]
%     \centering
%     \caption{Single-checkpoint object detection and semantic segmentation results for fMoW-full and fMoW-RGB.}
%     \label{tab:fmow-downstream}
%     \small
%     \begin{tabular}{llccc}
%         \toprule
%         \textbf{Task} &
%         \textbf{Dataset} &
%         \textbf{Metric} &
%         \textbf{fMoW-full} &
%         \textbf{fMoW-RGB} \\
%         \hline
%         Detection &
%         DIOR-R &
%         mAP &
%         0.18 &
%         \textbf{0.33} \\

%         Semantic segmentation &
%         m-chesapeake-landcover &
%         mIoU &
%         42.7 &
%         \textbf{45.38} \\

%         Semantic segmentation &
%         m-cashew-plantation &
%         mIoU &
%         26.35 &
%         \textbf{30.86} \\

%         \bottomrule
%     \end{tabular}
% \end{table}

\begin{table}[htbp]
    \centering
    \caption{Single-checkpoint object detection and semantic
    segmentation results for fMoW-full and fMoW-RGB.}
    \label{tab:fmow-downstream}

    \small
    \setlength{\tabcolsep}{4pt}
    \renewcommand{\arraystretch}{1.15}

    \begin{tabularx}{\linewidth}{
        @{}
        >{\hsize=1.2\hsize\linewidth=\hsize
          \raggedright\arraybackslash}X
        >{\hsize=0.8\hsize\linewidth=\hsize
          \raggedright\arraybackslash}X
        c
        c
        @{}
    }
        \toprule
        \textbf{Measurement}
        & \textbf{Dataset}
        & \textbf{fMoW-full}
        & \textbf{fMoW-RGB} \\
        \midrule

        Object detection mAP \mbox{(\%) $\uparrow$}
        & DIOR-R
        & 18.16
        & \textbf{33.27} \\
        \midrule

        Semantic segmentation mIoU \mbox{(\%) $\uparrow$}
        & m-chesapeake-landcover
        & 42.7
        & \textbf{45.38} \\
        \midrule

        Semantic segmentation mIoU \mbox{(\%) $\uparrow$}
        & m-cashew-plantation
        & 26.35
        & \textbf{30.86} \\
        \bottomrule
    \end{tabularx}
\end{table}

This case illustrates a central motivation for evaluating downstream performance throughout training: lower optimization or validation loss does not necessarily correspond to improved downstream utility; having automated checkpoint-level evaluation pipeline exposed this divergence during training.

\subsection{Vignette 2: Heterogeneous Downstream Learning Trajectories}

\begin{figure}[!t]
    \centering
    \includegraphics[width=\linewidth]{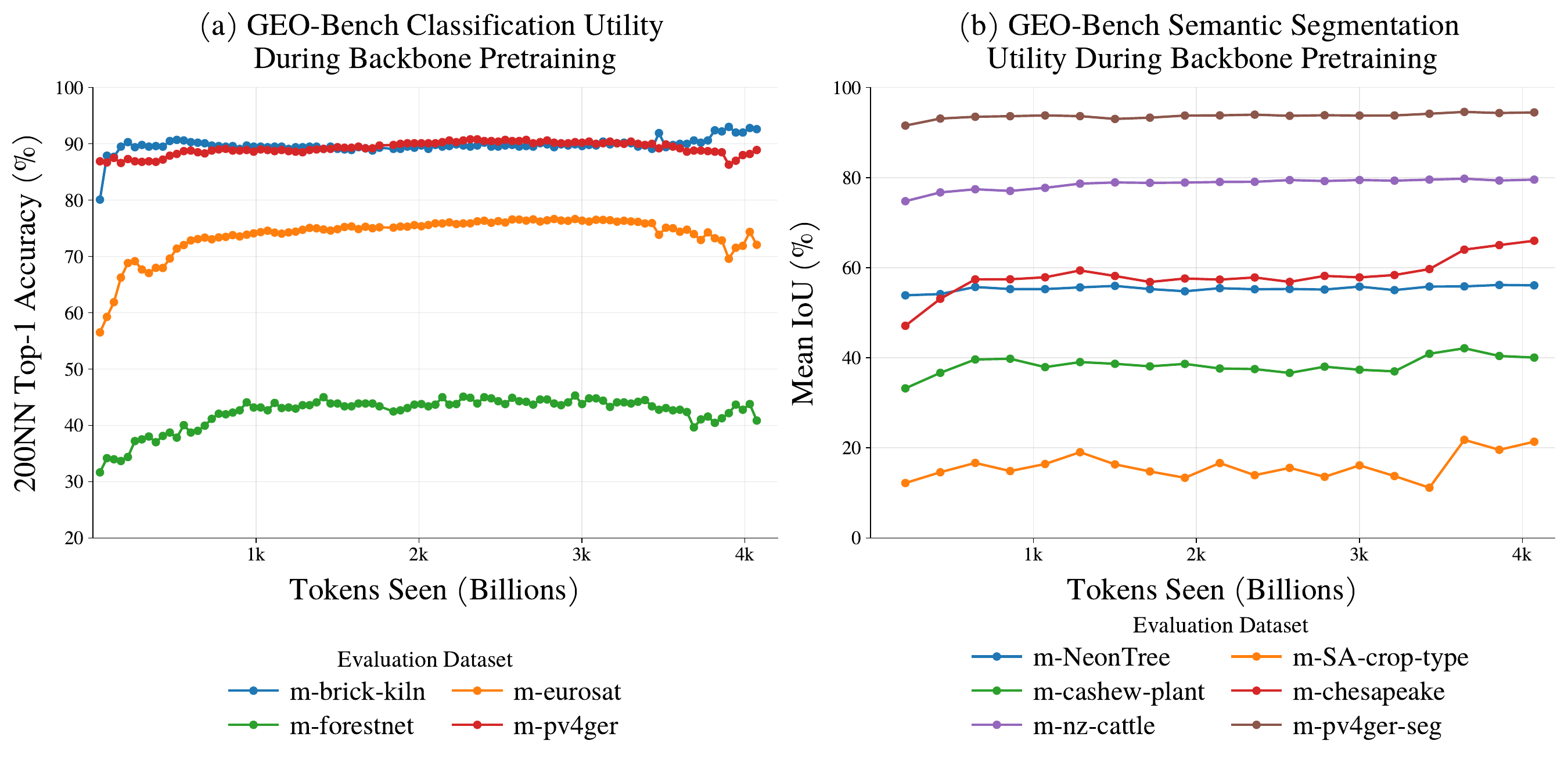}
    \caption{Checkpoint-level performance on GEO-Bench is measured using (a) 200NN top-1 classification accuracy and (b) semantic segmentation mIoU. The resulting trajectories show distinct patterns of improvement and saturation across datasets.}
    \Description{Two plots showing checkpoint-level classification accuracy and semantic segmentation performance across GEO-Bench datasets, with differing rates of improvement and saturation.}
    \label{fig:Heterogeneous-downstream-results}
\end{figure}

Checkpoint-level evaluation also revealed that downstream datasets respond differently to continued backbone pretraining. The resulting trajectories in Figure~\ref{fig:Heterogeneous-downstream-results} exhibited distinct patterns of improvement and saturation. For classification, m-pv4ger showed rapid early gains followed by relative stability, whereas m-forestnet improved during intermediate stages before declining at later checkpoints. For semantic segmentation, m-chesapeake-plantation achieved renewed gains after an extended plateau, while m-NeonTree remained comparatively stable across checkpoints.

% Some classification datasets, such as m-pv4ger, showed rapid improvements during early pretraining, followed by relatively stable performance despite continued training. In contrast, m-forestnet exhibited a non-monotonic trajectory, with improvements during intermediate stages followed by a decline at later checkpoints. Segmentation datasets also differed in their sensitivity to additional pretraining. For example, m-chesapeake-plantation exhibited renewed improvement after an extended period of relatively stable performance, whereas m-NeonTree showed comparatively limited changes across the evaluated checkpoints.

These differences demonstrate that apparent performance saturation on one downstream dataset does not necessarily imply saturation of the learned representation across other tasks. Rather than relying on a single benchmark as a proxy for overall model capability, our framework considers the collective evidence from multiple downstream datasets.

\subsection{Vignette 3: Data Preprocessing Errors}
% By saving reconstructed image chips at intermediate checkpoints, our evaluation pipeline enables qualitative monitoring of reconstruction quality throughout training. 
Visual inspection of imagery and its reconstructions provided an important diagnostic signal, revealing unexpected artifacts that prompted further investigation of the imagery supplied to the model. These investigations identified two preprocessing issues: erroneous orthorectification of the source imagery and incorrect normalization of panchromatic inputs.

\paragraph{Orthorectification.}

\begin{figure}[!t]
    \centering
    \includegraphics[width=\linewidth]{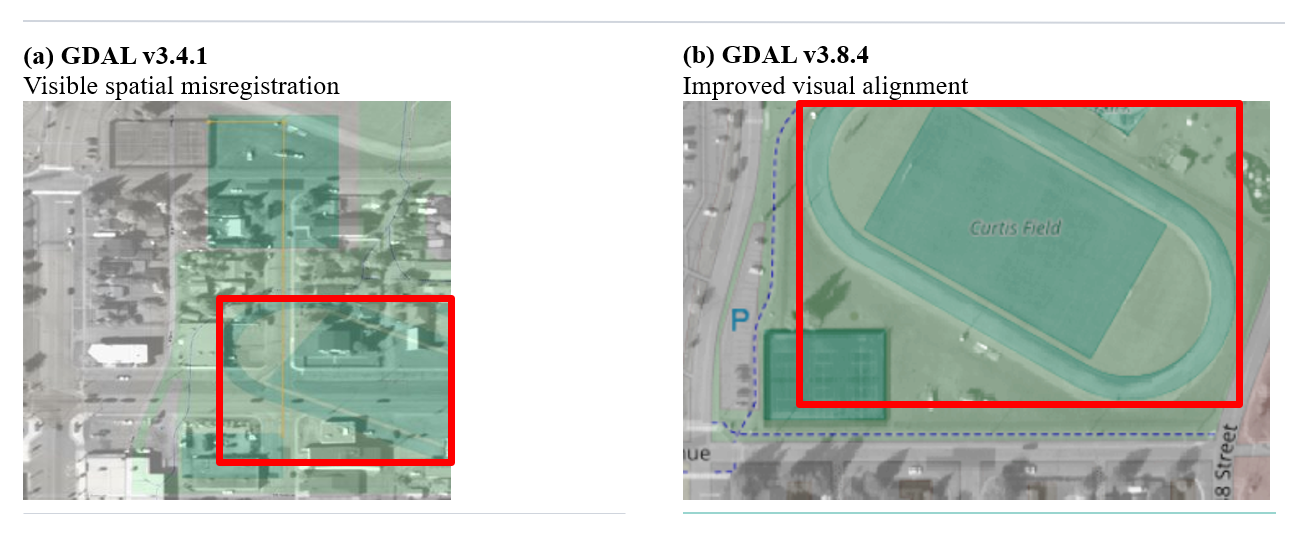}
    \caption{Qualitative comparison of geospatial alignment using GDAL v3.4.1 and v3.8.4. Red outlines identify the output image footprints relative to the reference map. Imagery processed with GDAL v3.4.1 (a) exhibits visible spatial misregistration, whereas the GDAL v3.8.4 output (b) shows improved visual alignment with the reference map.}
    \Description{Two satellite imagery comparisons showing output image footprints relative to a reference map. The output generated using GDAL 3.8.4 shows improved spatial alignment compared with GDAL 3.4.1.}
    \label{fig:ortho-comparison}
\end{figure}

Our data preparation pipeline orthorectifies raw satellite imagery before training. Manual visualization of the orthorectified imagery and its associated labels revealed spatial misalignment in the preprocessed inputs, prompting inspection of the upstream imagery pipeline. For details on label creation,
see~\cite{wickrema2025scaling}.
% Reconstruction monitoring revealed unexpected artifacts in chips derived from a subset of preprocessed inputs, prompting inspection of the upstream imagery pipeline. 
We traced the behavior to GDAL v3.4.1 when orthorectifying imagery containing rational polynomial coefficient (RPC) metadata in geographic coordinates (EPSG:4326). In this configuration, the orthorectification workflow produced invalid output extents, consistent with incorrect or overly broad output-bound calculations. Figure~\ref{fig:ortho-comparison} illustrates differences in
geospatial alignment between representative outputs processed
with different GDAL versions. The red outlines identify the output image footprints used for comparison: imagery processed with GDAL v3.4.1 is substantially displaced relative to the reference map, whereas the GDAL v3.8.4 output shows improved alignment. Although correcting the orthorectification issue did not yield a noticeable improvement in the evaluated downstream metrics, the framework enabled prompt, directly comparable evaluation of both configurations using the same task suite, tracking, and artifact structure.

\begin{figure}[!t]
    \centering
    \includegraphics[width=\linewidth]{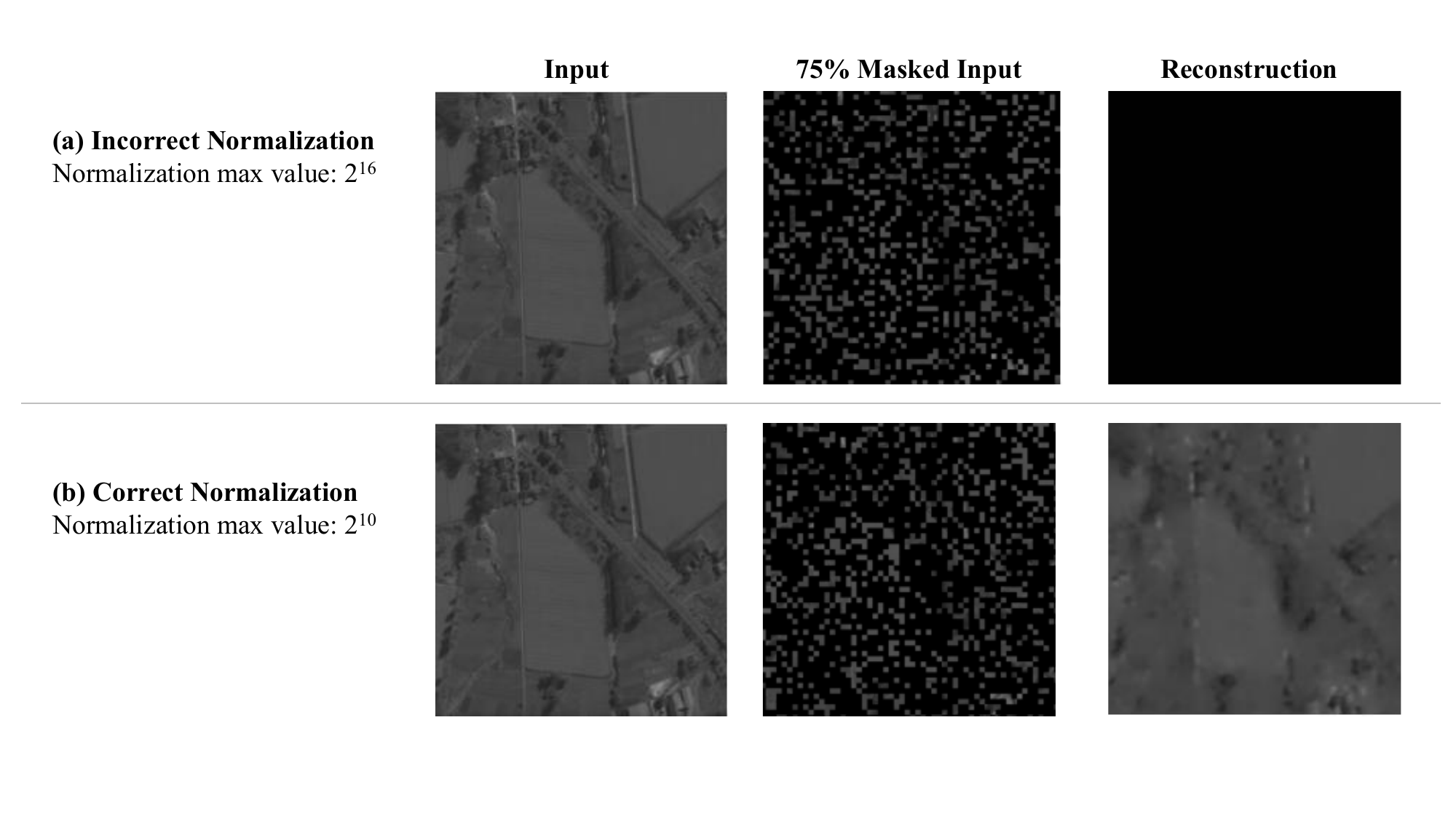}
    \caption{PAN-only reconstructions of the same input image under two
    normalization settings. (a) The model trained with the incorrect $2^{16}$
    normalization range produces a nearly black reconstruction. (b) The model
    trained with the corrected $2^{10}$ range recovers visible image structure.}
    \Description{Side-by-side panchromatic image reconstructions comparing the effects of incorrect and corrected input normalization.}
    \label{fig:recon-pan-only}
\end{figure}

\paragraph{Normalization.} Reconstruction monitoring revealed an issue with the normalization of panchromatic (PAN) imagery. Although the affected inputs passed through the preprocessing pipeline and training proceeded without error, visual inspection of the reconstructed imagery indicated unexpected degradation in reconstruction quality. Further investigation traced this behavior to an incorrect normalization scale applied to the PAN inputs. The metadata for the dataset provided channel-specific maximum values for the red, green, and blue channels but lacked a corresponding entry for the PAN channel, identified as \texttt{gray}. Consequently, the normalization pipeline fell back to a scale based on the 16-bit data type ($2^{16}$), rather than the intended 10-bit PAN scale ($2^{10}$), reflecting the actual sensor dynamic range. This discrepancy reduced normalized PAN pixel values by a factor of 64, substantially compressing their range. Correcting the max pixel value configuration and training from scratch restored the intended input scale and improved reconstruction quality, as visible in Figure~\ref{fig:recon-pan-only}. With a training budget of approximately 20 billion tokens, at their respective last reported checkpoints, the models trained with corrected and incorrect normalization achieved 51.83\% and 37.11\% 200NN top-1 accuracy on m-eurosat, respectively, as observed in Figure~\ref{fig:norm-comparison}. Details on the training configurations are provided in Appendix~\ref{app:preprocessing-training-config}. 

\begin{figure}[!t]
    \centering
    \includegraphics[width=\linewidth]{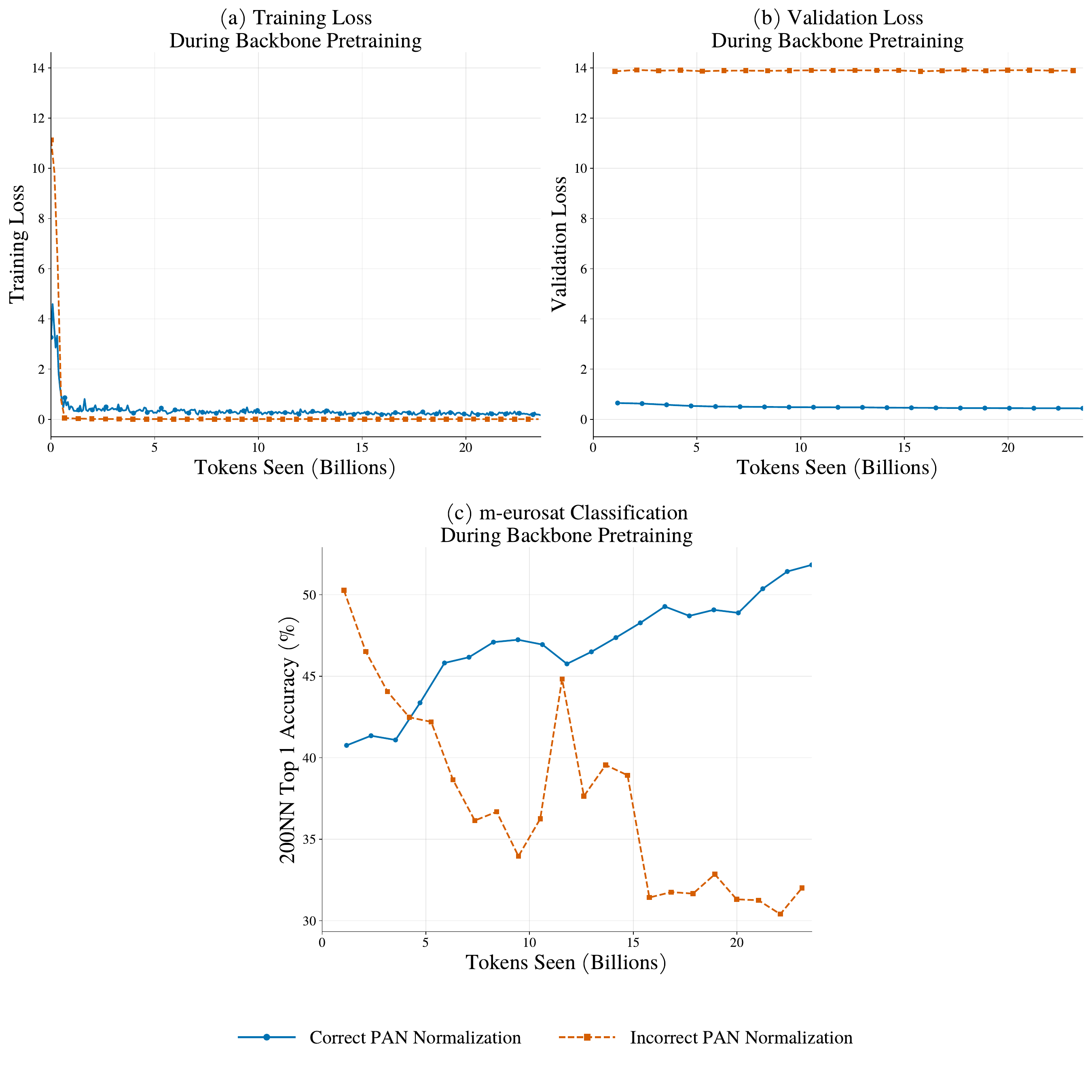}
    \caption{Comparison of correct and incorrect PAN normalization during backbone pretraining: (a) training loss, (b) validation loss, and (c) m-euroSAT 200NN top-1 accuracy. Despite low training loss, incorrect normalization is associated with high validation loss and declining downstream accuracy.}
    \Description{Three plots comparing training loss, validation loss, and classification accuracy under correct and incorrect panchromatic normalization.}
    \label{fig:norm-comparison}
\end{figure}

This case illustrates how qualitative inspection can guide corrective interventions, while downstream evaluation assesses their benefits beyond reconstruction quality or pretraining loss alone.

\subsection{Vignette 4: Rapid Parameter Shrinkage}
\label{sec:parameter-shrinkage}
\begin{figure}[htbp]
    \centering
    \includegraphics[width=\linewidth]{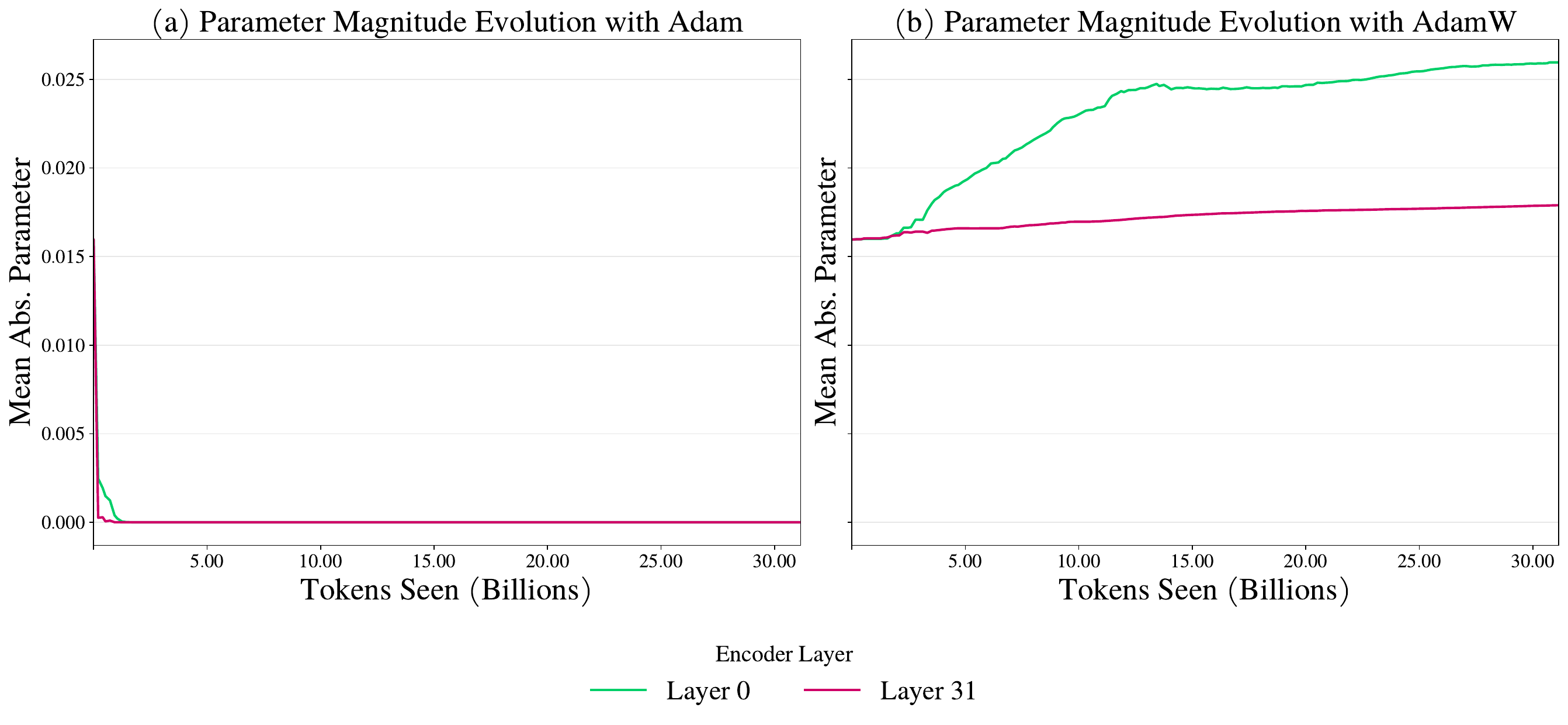}
    \caption{Evolution of mean absolute trainable parameter magnitudes in selected ViT-large encoder dense layers. The Adam configuration (a) exhibited pronounced parameter shrinkage, whereas AdamW (b) maintained comparatively stable parameter magnitudes over the same interval.}
    \Description{Plots comparing the evolution of mean absolute parameter magnitudes in selected transformer encoder layers under Adam and AdamW optimization.}
    \label{fig:weight-shrinkage}
\end{figure}

To complement the automated evaluation pipeline, we implemented custom logging callbacks to track the mean and maximum absolute magnitudes of trainable parameters in selected ViT layers throughout training, callback details provided in Section~\ref{sec:parameter-maginute-monitoring-callback}.
%For each monitored module, these statistics were computed from the absolute values of its trainable parameters, including weights and biases. 
The diagnostics were motivated by earlier runs in which rapidly decreasing parameter magnitudes were accompanied by poor model performance and the eventual appearance of \texttt{NaN} values in model weights. 
% In subsequent experiments, we used these measurements to investigate the effects of optimizer choice, learning rate, and weight decay coefficient on parameter evolution. 
Figure~\ref{fig:weight-shrinkage} compares the pronounced decline in parameter magnitudes observed with the tested Adam configuration and the more stable trajectories produced by AdamW. Training configurations for both runs is reported in Appendix~\ref{app:parameter-shrinkage} and Table~\ref{tab:optimizer-downstream-comparison} summarizes the downstream performance gains between Adam and AdamW optimizers at the same training token budget.

\begin{table}[t]
    \centering
    \caption{Comparison of the tested Adam and AdamW configurations
    at a matched pretraining budget of 30 billion tokens.}
    \label{tab:optimizer-downstream-comparison}

    \small
    \setlength{\tabcolsep}{4pt}
    \renewcommand{\arraystretch}{1.15}

    \begin{tabularx}{\linewidth}{
        @{}
        >{\hsize=1.2\hsize\linewidth=\hsize
          \raggedright\arraybackslash}X
        >{\hsize=0.8\hsize\linewidth=\hsize
          \raggedright\arraybackslash}X
        c
        c
        @{}
    }
        \toprule
        \textbf{Measurement}
        & \textbf{Dataset}
        & \textbf{Adam}
        & \textbf{AdamW} \\
        \midrule

        KNN top-1 accuracy \mbox{(\%) $\uparrow$}
        & m-eurosat
        & 42.57
        & \textbf{51.53} \\
        \midrule

        Semantic segmentation mIoU \mbox{(\%) $\uparrow$}
        & m-cashew-plantation
        & 25.15
        & \textbf{32.70} \\
        \midrule

        Averaged masked reconstruction error \mbox{$L_1$ $\downarrow$}
        & m-eurosat sampled images
        & 0.027
        & \textbf{0.024} \\
        \bottomrule
    \end{tabularx}
\end{table}

A plausible explanation for this difference lies in how the optimizers apply regularization. Adam with $L_2$ regularization incorporates the penalty into the gradient and, consequently, its adaptive moment estimates, whereas AdamW decouples weight decay from the gradient-based update \cite{loshchilov2019decoupled}. This distinction may have contributed to the more stable parameter magnitudes observed with our AdamW configuration.

These findings informed the optimizer and hyperparameter settings adopted in subsequent larger-scale training runs, in which the rapid parameter shrinkage observed in earlier experiments did not recur. 

%  \begin{table}[t]
%     \centering
%     \caption{Comparison of the tested Adam and AdamW configurations
%     at a matched pretraining budget of 30 billion tokens.}
%     \label{tab:optimizer-downstream-comparison}

%     \small
%     \setlength{\tabcolsep}{4pt}
%     \renewcommand{\arraystretch}{1.15}

%     \begin{tabularx}{\linewidth}{
%         @{}
%         >{\raggedright\arraybackslash}X
%         c
%         c
%         >{\raggedright\arraybackslash}X
%         @{}
%     }
%         \toprule
%         \textbf{Measurement}
%         & \textbf{Dataset}
%         & \textbf{Adam}
%         & \textbf{AdamW} \\
%         \midrule

%         KNN top-1 accuracy (\%) $\uparrow$ 
%         & m-eurosat
%         & $42.57$
%         & \textbf{51.53}\\
%         \hline

%         Semantic segmentation mIoU (\%) $\uparrow$
%         & m-cashew-plantation
%         & $25.15$
%         & \textbf{32.70}\\
%         \hline
%         Averaged masked reconstruction error L1 $\downarrow$ 
%         & m-eurosat sampled images
%         & $0.027$
%         & \textbf{0.024}\\
%         \bottomrule
%     \end{tabularx}

%     \vspace{4pt}
% \end{table}

\subsection{Vignette 5: Diagnosing GPU Communication and Hardware Failures}
We also experienced GPU hardware physical failures during distributed training runs. The checkpoint-level evaluation pipeline provided some initial insights by reporting that the downstream score of GEO-Bench classification datasets all collapsed to random classes, while the saved reconstruction visualizations became uniformly white. These simultaneous changes in quantitative and qualitative checkpoint evidence indicated anomalous model behavior and prompted further investigation.

An NCCL (NVIDIA Collective Communications Library) error was subsequently reported during distributed training. Follow-up system investigation identified damage to a physical GPU communication connection as the underlying hardware failure. The evaluation framework did not independently diagnose the hardware cause; rather, it provided an earlier checkpoint-level indication that model behavior had become abnormal. Retaining downstream metrics and reconstruction artifacts alongside training records provided additional diagnostic context and identified the exact checkpoint from which to resume training.

\section{Discussion and Limitations}
\label{sec:discussion}

Continuous downstream evaluation is valuable for remote sensing foundation models because training loss alone is insufficient to establish transfer quality. Across sensors, spatial resolutions, geographic regions, and target tasks, checkpoints with promising training trajectories may yield unequal downstream performance. Evaluating checkpoints throughout training therefore provides task-specific evidence alongside training diagnostics.

Automated evaluation introduces operational tradeoffs. Downstream jobs consume accelerator time, storage bandwidth, and scheduler capacity, while result availability depends on queue conditions and task cost. Lightweight evaluations such as KNN classification can provide relatively rapid feedback, whereas semantic segmentation, detection, and reconstruction require more substantial resources. In the current implementation, individual target status is tracked during execution, but parent run metrics are aggregated only after all requested targets have completed successfully or been skipped. A slow target can therefore delay the consolidated checkpoint summary. Configurable target selection allows users to balance feedback timeliness against diagnostic depth.

Within our experimental environment, short ablation runs cost approximately \$300 to \$10,000 in equivalent cloud costs \cite{aws_pricing_calculator_2026}, depending on model size, duration, and allocated resources, compared with approximately \$350,000 for a large-scale foundation model training run. An individual ablation therefore represents roughly 0.1–3\% of the full-run cost. This difference supports staged experimentation: relatively low-cost studies compare data representations and training configurations, while checkpoint-level downstream and diagnostic evidence informs which candidates warrant larger allocations.

The selected evaluation tasks remain proxies for intended real-world applications. Using complementary benchmarks reduces reliance on any single proxy but does not replace evaluation on the final intended application. Because checkpoint-level metrics are visible throughout experimentation, they should be interpreted as recurring development signals rather than untouched final estimates of generalization. The framework therefore provides systematic evidence for human decision-making rather than automatically selecting a universally optimal configuration.

\section{Conclusion}

We presented a checkpoint-driven automated evaluation framework for remote sensing foundation model training. The framework connects saved checkpoints to configurable downstream evaluations, asynchronous Slurm execution, and MLflow-linked artifacts and status records. By making task-specific evidence available during training, it supports review of downstream behavior alongside
optimization diagnostics rather than only after a training run has completed.

The case studies illustrate how this workflow supported investigation of optimization instability, input processing errors, and data representation differences. These examples are diagnostic rather than a comprehensive
benchmark of all candidate configurations, and automated evaluation still requires task-specific resources and human interpretation. Future work will extend the evaluation suite to additional datasets and tasks and investigate policies for selecting the checkpoints that merit evaluation.

\section*{Availability}

The automated evaluation framework, associated launch configurations, and experiment-tracking artifacts are not publicly released. This paper documents the framework design, operational workflow, and representative experimental settings to support adaptation of similar checkpoint-level evaluation practices in other large-scale foundation model training environments.

\begin{credits}
    \subsubsection{\ackname}
        This work was supported by the MITRE Independent Research and Development Program.

    \subsubsection{\discintname}
        The authors have no competing interests to declare that are relevant to the content of this article.

    \subsubsection{NOTICE.}
        Portions of this technical data were produced for the U. S. Government under Contract No. FA8702-19-C-0001 and W56KGU-18-D-0004, and are subject to the Rights in Technical Data-Noncommercial Items Clause DFARS 252.227-7013 (FEB 2014).\\
\end{credits}
\begin{center}
    \textbf{\textcopyright 2026 The MITRE Corporation}
\end{center}

\raggedright \textbf{Approved for Public Release; Distribution Unlimited. Public Release Case Number 26-2233.}
    
%
% ---- Bibliography ----
%
% BibTeX users should specify bibliography style 'splncs04'.
% References will then be sorted and formatted in the correct style.
%
\bibliographystyle{splncs04}
\bibliography{scaling}

\appendix

\section{Evaluation Pipeline Operations}
\label{app:pipeline-operations}

\subsection{Checkpoint Handoff and Persistent State}

The checkpoint-mirroring callback copies a saved checkpoint to the evaluation inbox before copying its associated metadata sidecar. A checkpoint is eligible for evaluation only when both the checkpoint file and matching metadata JSON file are present; the metadata sidecar therefore serves as the readiness signal for the watcher script. The callback copies the checkpoint to the evaluation inbox before copying its associated metadata sidecar. The watcher requires both files to be present
before attempting evaluation, treating the metadata sidecar as the signal that the checkpoint--metadata pair is ready for evaluation.

Evaluation state is persisted in the checkpoint metadata rather than solely in the watcher script. The metadata records the selected target evaluations, state per target, Slurm job identifier, output location, and available failure information. Persisting this information allows a later invocation of the evaluation runner to recover the status of previously submitted targets, including after the watcher script or runner is restarted.

\subsection{Status Reconciliation and Failure Handling}

Each requested evaluation target is tracked independently as \texttt{REQUESTED}, \texttt{SUBMITTED}, \texttt{RUNNING}, \texttt{DONE},
\texttt{FAILED}, or \texttt{SKIPPED}. On a subsequent runner invocation, targets marked \texttt{DONE} or \texttt{SKIPPED} are not resubmitted. Targets marked \texttt{SUBMITTED} or \texttt{RUNNING} are reconciled against their Slurm job status. When Slurm reports a non-successful completed job, including cancellation, timeout, or preemption, the corresponding target is recorded as \texttt{FAILED}.

A failed target may be requested again during a later non-refresh evaluation invocation. A checkpoint with both successful and failed targets receives an overall \texttt{PARTIAL\_FAILED} evaluation status, while preserving the individual target status, job identifier, output location, and failure message in its metadata. The current implementation does not independently verify the completeness of expected evaluation outputs after a successful scheduler exit, and it does not automatically schedule retries.

\subsection{Operating Modes and Backlog Management}

The default operating mode submits evaluations for checkpoints sequentially and monitors their completion before advancing to the next one. Submit-only mode (\texttt{--submit\_only}) decouples checkpoint submission from completion monitoring, allowing evaluations from multiple checkpoints to remain queued concurrently. Refresh-only mode (\texttt{--refresh\_only}) submits
no new jobs; instead, it queries Slurm to reconcile existing job states, updates checkpoint metadata, and records summary metrics when all requested targets have completed successfully or have been skipped. When evaluation throughput is lower than checkpoint production, checkpoints may accumulate in the \texttt{REQUESTED}, \texttt{SUBMITTED}, or \texttt{RUNNING} states. Target filtering, submit-only execution, and refresh-only reconciliation allow an operator to manage this backlog while retaining the status and artifact record for each checkpoint.

\section{Downstream Evaluation Configurations}
\label{app:downstream-eval-config}

The following subsections describe the downstream evaluation protocols for classification, semantic segmentation, and object detection tasks. Within each ablation study, evaluation configurations were held consistent across checkpoints to support comparable performance trajectories.

\subsection{Reconstruction Monitoring}
\label{app:reconstruction-monitoring}
Qualitative reconstruction monitoring was performed exclusively for the ScaleMAE autoencoder models. A custom callback saved input images during training for subsequent reconstruction and qualitative assessment of the model's behavior across checkpoints. Three complementary monitoring strategies were used. First, image chips from the most recent training batch were saved to provide samples for later qualitative inspection of reconstruction behavior on data encountered during training. Second, a fixed subset of images from the validation dataset was retained for repeated reconstruction across training checkpoints. Using the same validation samples enabled more consistent visual comparisons and reduced variation associated with differences in image content. Third, a fixed set of images from the GEO-Bench classification datasets was selected and reconstructed across saved checkpoints, providing an additional qualitative perspective on how reconstruction quality evolved throughout pretraining. More details about the custom callback are explained in Section \ref{sec:training-callbacks}. 

\subsection{K-Nearest-Neighbor Classification}
\label{app:knn-config}

We evaluated the pretrained representations using a k-nearest-neighbor (KNN) classification protocol based on the DINOv3\footnote{https://github.com/facebookresearch/dinov3} evaluation framework. The pretrained ViT backbone was used as a frozen feature extractor, without updating its parameters or training an additional parametric classification head. For each downstream dataset, reference features and their corresponding labels were extracted from the GEO-Bench training split, while classification performance was evaluated on the validation split. Only the class (CLS) token representation was used as the image-level feature embedding. Extracted feature vectors were L2-normalized, and nearest neighbors were identified using cosine similarity. Input images were resized to $224\times224$ pixels, with the three input channels normalized using a mean and standard deviation of $(0.5,0.5,0.5)$. Classification was performed using similarity-weighted nearest neighbor voting. Given a query feature vector, the implementation computed similarities with the reference features and applied temperature-scaled softmax weighting to the selected neighbors. We evaluated $k\in\{10,20,100,200\}$ using a temperature of $0.07$. Classification performance was assessed using the top-1 accuracy metric.

\subsection{Semantic Segmentation: Dense Prediction Transformer}
\label{app:segmentation-config}

We evaluated GEO-Bench semantic segmentation using a Dense Prediction Transformer (DPT) decoder~\cite{Ranftl2021VisionTF}
with a frozen ScaleMAE Vision Transformer backbone. Features were extracted from four backbone layers selected according to encoder depth (Table~\ref{tab:detection-feature-layers}). The decoder used 256 channels and post-processing channel
dimensions of $(128,256,512,1024)$.

The GEO-Bench training and validation splits were used for decoder training and evaluation, respectively. Training images
were resized to $224\times224$ pixels, with random horizontal flipping at a probability of $0.5$. The decoder was trained
for 40,000 iterations using cross-entropy loss, a learning rate of $10^{-4}$, weight decay of $10^{-3}$, and gradient
clipping at $1.0$. The \texttt{WarmupOneCycleLR} scheduler used 1,500 warmup iterations, a warmup ratio of $10^{-3}$,
and cosine annealing.

Performance was evaluated every 1,000 iterations using mIoU. Evaluation used sliding-window inference with a stride of 112 pixels.

\subsection{Object Detection: Faster R-CNN}
\label{app:detection-config}

We evaluated DIOR-R using Faster R-CNN~\cite{ren2015fasterrcnn} with oriented bounding-box prediction, implemented in MMDetection~\cite{chen2019mmdetection} and MMRotate~\cite{zhou2022mmrotate}. The pretrained ScaleMAE Vision Transformer backbone remained frozen. Features from four transformer layers, selected according to encoder depth (Table~\ref{tab:detection-feature-layers}), were adapted to spatial strides of 4, 8, 16, and 32 pixels. A Feature Pyramid Network (FPN) produced five feature levels with 256 channels each for the oriented region proposal network and bounding-box prediction head.

\begin{table}[htbp]
    \centering
    \caption{Transformer layers used for detection feature
    extraction. Indices are zero-based.}
    \label{tab:detection-feature-layers}
    \small
    \begin{tabular}{cc}
        \hline
        \textbf{Encoder depth} & \textbf{Selected layer indices} \\
        \hline
        12 & $(5,7,9,11)$ \\
        24 & $(7,11,15,23)$ \\
        32 & $(11,15,23,31)$ \\
        48 & $(19,27,35,47)$ \\
        \hline
    \end{tabular}
\end{table}

Training images were resized to fit within $448\times448$ pixels while preserving aspect ratios. Augmentation applied horizontal, vertical, or diagonal flipping with an overall probability of $0.75$. The detector was trained for 12 epochs using AdamW with a learning rate of $10^{-4}$ and weight decay of $0.01$. The learning rate schedule used linear warmup over 500 iterations, followed by decay by a factor of $0.1$ at epochs 8 and 11.

Detection performance was measured using mAP for oriented bounding boxes, computed with the MMRotate \texttt{DOTAMetric} evaluator.

\subsection{fMoW Partition Use and Benchmark Interpretation}
\label{app:fmow-partition-use}

The fMoW test partition was excluded from the data mixtures used for foundation model pretraining, as described in~\cite{wickrema2026palebluedot}. During downstream fMoW detection evaluation, the pretrained encoder remained frozen while task-specific Faster R-CNN \cite{ren2015fasterrcnn} detection components were fitted using the fMoW training and validation partitions. Inference and mean average precision computation were then performed on the fMoW test partition. Consequently, fMoW test images were not used to fit the pretrained backbone or the downstream detector.

The framework logs fMoW detection metrics for multiple saved checkpoints, and these measurements can be inspected while experiments are in progress. We therefore use fMoW test performance as a recurring development measurement for comparing checkpoint trajectories rather than as an untouched final estimate of generalization. A final deployment-oriented assessment would require a separately held-out evaluation set that is not repeatedly consulted during experimental development. The separation described above is enforced at the official fMoW dataset partition level.

\section{Vignette-Specific Training Configurations}
\label{app:vignette-training-configurations}

\subsection{Pretraining Configuration for the fMoW Representation Comparison}
\label{app:fmow-pretraining-config}

For the fMoW-full and fMoW-RGB run, we pretrained a ViTScaleMAE-base model using GPTK, with 12 encoder layers and a hidden dimension of 768. Three-channel RGB imagery was resized to $448 \times 448$ pixels and min--max normalized, with $4 \times 4$-pixel patches and a masking ratio of 0.75. Training used AdamW with a learning rate of $10^{-4}$ and weight decay of $10^{-4}$. The job used 8 GPUs on a single Slurm node, with a per-process batch size of 40 for both training and validation. Gradients were accumulated over 15 training batches, yielding a nominal effective training batch size of 4,800 image chips per optimizer update. Training was configured for 5,000 optimizer updates with random seed 42. Validation was configured every 500 training batches, while checkpoints were saved every 500 optimizer updates, retaining all scheduled checkpoints.

\subsection{Pretraining Configuration for Heterogeneous Downstream Learning Trajectories}
\label{app:trajectory-pretraining-config}

For the heterogeneous downstream learning-trajectory analysis, we configured a ViTScaleMAE-large model using GPTK, with $4 \times 4$-pixel patches. The Slurm job requested 15 nodes with 8 GPUs each for a total allocation of 120 GPUs. Training and validation used a  batch size of 32. This corresponds to a nominal effective training batch size of 3,840 image chips per optimizer update. Optimization used AdamW with a learning rate of $10^{-4}$ and weight decay of $10^{-4}$. 

\subsection{Optimizer Configurations and Parameter-Magnitude Diagnostics}
\label{app:parameter-shrinkage}

For the parameter shrinkage observations,  we report the training configurations in Table~\ref{tab:optimizer-configurations}. Both optimizers were evaluated under matched training configurations to isolate the effect of their respective weight decay formulations on parameter magnitudes.

\begin{table}[htbp]
    \centering
    \caption{Optimizer and training configurations used
    in the parameter-magnitude comparison.}
    \label{tab:optimizer-configurations}
    \small
    \begin{tabular}{lcc}
        \hline
        \textbf{Parameter} & \textbf{Adam} & \textbf{AdamW} \\
        \hline
        Optimizer & Adam & AdamW \\
        Learning rate & $10^{-4}$ & $10^{-4}$ \\
        Weight decay & $10^{-4}$ & $10^{-4}$ \\
        Maximum epochs & 60 & 60 \\
        LR scheduler & WarmupStableDecayLR & WarmupStableDecayLR \\
        Warmup fraction & 0.1 & 0.1 \\
        Cooldown fraction & 0.1 & 0.1 \\
        Cooldown schedule & 1-sqrt & 1-sqrt \\
        Epoch ratio & 1.0 & 1.0 \\
        Minimum LR ratio & 0.01 & 0.01 \\
        Per-device batch size & 4 & 4 \\
        Gradient accumulation & 1 & 1 \\
        Gradient clipping & 1 & 1 \\
        Random seed & 42 & 42 \\
        \hline
    \end{tabular}
\end{table}

\subsection{Data Preprocessing and Orthorectification Training Configurations}
\label{app:preprocessing-training-config}

For the correct data preprocessing and normalization runs, we configured a ViTScaleMAE-base model with $4 \times 4$-pixel patches and a maximum training budget of 50 epochs. Optimization used AdamW with a learning rate of $10^{-4}$ and weight decay of $10^{-4}$. The job requested 8 GPUs on a single Slurm node, with a per-process batch size of 40 for both training and validation and no gradient accumulation across batches. This corresponds to a nominal effective training batch size of 320 image chips. 

\section{Cost Estimation Method}
\label{app:cost-estimation}

The cost estimates referenced in Section~\ref{sec:discussion} were calculated using the GPU allocation, runtime, and compute-accounting rates applicable to the experimental environment. GPU usage was estimated from the number of allocated GPUs and the duration of each training run. To provide a reference for the equivalent cost of commercial cloud computing, these resource requirements were mapped to comparable AWS GPU instances, with pricing obtained from the AWS Pricing Calculator~\cite{aws_pricing_calculator_2026}.

They represent direct computational costs and exclude personnel time, data preparation, storage, and other infrastructure costs. The estimates are intended to contextualize the relative computational requirements of exploratory and full-scale training experiments rather than establish a comprehensive cost model for remote sensing foundation model development.

\end{document}